\documentclass[10pt,twocolumn,letterpaper]{article}

\usepackage[pagenumbers]{cvpr} 

\usepackage{xcolor}
\usepackage{float}
\usepackage{tabularx}

\definecolor{cvprblue}{rgb}{0.21,0.49,0.74}
\usepackage[pagebackref,breaklinks,colorlinks,allcolors=cvprblue]{hyperref}

\usepackage{xcolor}

\newcommand{\namess}{Neuro4D }
\newcommand{\name}{Neuro4D}

\def\confName{CVPR}
\def\confYear{2027}

\title{\name: Neuromorphic Event-Guided Feed-Forward Dense 4D Reconstruction from RGB Videos}

\author{Dulanga Weerakoon$^{1}$ \quad Kaichen Zhou$^{2,5}$ \quad Darshana Rathnayake$^{1}$ \quad Hemanth Sabbella$^{3}$\\
Do Van Minh$^{1}$ \quad Alok Prakash$^{1}$ \quad Fangneng Zhan$^{2,4}$ \quad Mengyu Wang$^{5}$\\
Paul Pu Liang$^{2}$ \quad Sanjay E. Sarma$^{2}$ \quad Archan Misra$^{3}$\\[0.4em]
{\normalsize $^{1}$Singapore-MIT Alliance for Research \& Technology Centre}\\
{\normalsize $^{2}$Massachusetts Institute of Technology \quad $^{3}$Singapore Management University}\\
{\normalsize $^{4}$The Hong Kong University of Science and Technology \quad $^{5}$Harvard University}
}

\begin{document}
\maketitle
\begin{figure}
    \centering
    \includegraphics[width=1\linewidth]{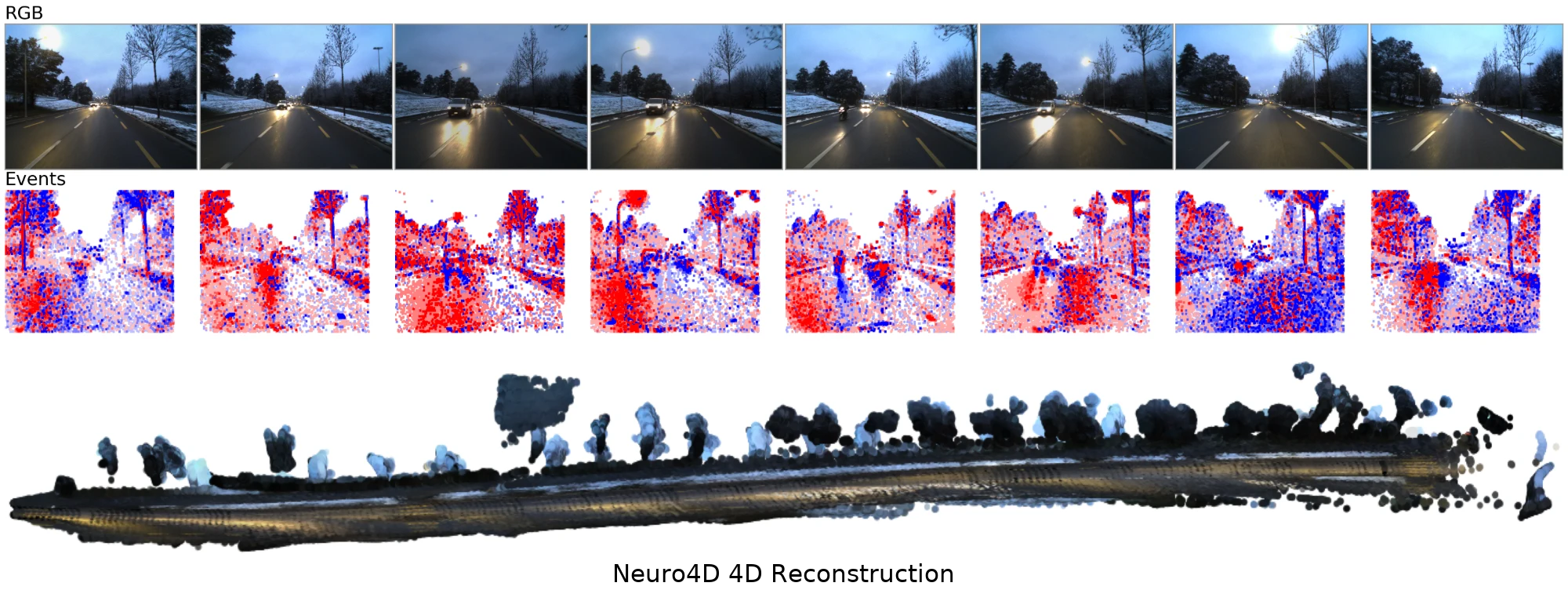}
    \caption{\textbf{Dense 4D reconstruction from sparse RGB and events.} \namess combines temporally sparse RGB observations (top) with event measurements, represented as voxel grids (middle), to reconstruct scene geometry and camera motion at every reconstruction time step.}
    \label{fig:teaser}
    \vspace{-0.2in}
\end{figure}

\begin{abstract}


Reconstructing dynamic 3D scenes over time (4D reconstruction) from a single moving camera is important for robotics and AR/VR. However, existing RGB-only feed-forward methods are vulnerable to motion blur and temporal aliasing under rapid camera or object motion. Event cameras asynchronously capture per-pixel brightness changes at microsecond resolution, providing complementary temporal information between RGB frames. We introduce \name, the first single-stage feed-forward 4D reconstruction pipeline that fuses events and RGB images. \namess pairs event voxels at fine-grained reconstruction time steps with the most recently captured RGB frame and fuses their features through a learned RGB-staleness conditioning. Using five benchmark datasets, we evaluate \namess under three challenging conditions for RGB-based 4D reconstruction: fast object motion, low illumination, and temporal aliasing. \namess improves threshold accuracy over the state-of-the-art by 10.11\% on fast-motion sequences, 23.27\% under temporal aliasing with eightfold RGB subsampling, and 1.53--4.66\% across low-light sequences.\footnote{Code available at: \url{https://github.com/dulangaweerakoon/Neuro4D.git}}
\end{abstract}

\section{Introduction}
\label{sec:intro}

Recovering the time-varying 3D geometry of a dynamic scene together with the camera trajectory from monocular video---commonly referred to as \emph{4D reconstruction}---is an important capability for autonomous driving, robotics, and mixed reality applications. Recent work such as CL4D~\cite{hewagamage2026cl4d} explores dynamic 4D point clouds as an alternative to conventional 2D video inputs for vision-language reasoning over scene geometry and motion, further motivating accurate 4D reconstruction from videos. The problem is especially challenging because camera ego-motion is entangled with the independent motion of objects in the scene, violating the static-world assumption that underlies classical structure-from-motion, SLAM, and multi-view stereo pipelines~\cite{cai2026mem4d,page4d,zhou2023dynpoint}. A major shift in this direction came with DUSt3R~\cite{wang2024dust3r}, which directly regresses dense pointmaps from uncalibrated and unposed image pairs, allowing camera parameters, depth, and correspondences to be recovered from a shared representation. MonST3R~\cite{zhang2025monst3r} extended this formulation to dynamic scenes through fine-tuning on dynamic data, motivating a rapidly growing line of work. Recent methods combine per-frame geometry with motion cues such as optical flow, point tracks, and dynamic masks~\cite{wang2025c4d,park2026track3r}, while others extend the formulation to multi-frame and streaming settings using 3D foundation models~\cite{wang2025vggt,wang2025cut3r,lan2026stream3r,page4d}. As a result, temporally consistent video depth has become one of the key outputs of modern 4D reconstruction systems. However, these systems still rely almost entirely on a single sensing modality.

This reliance on RGB frames means that existing methods inherit the limitations of conventional cameras. Fast motion can cause severe motion blur, low-light and high-contrast conditions can remove useful visual information, and the fixed frame rate leaves scene dynamics between consecutive frames unobserved. Event cameras provide a natural complement to frame-based sensing. Rather than capturing complete images at fixed intervals, they asynchronously report per-pixel brightness changes with microsecond temporal resolution, offer a higher dynamic range than conventional cameras, and are largely free from motion blur~\cite{hidalgo2020e2depth,gehrig2021ram}. These properties allow event cameras to preserve useful structural information precisely in conditions where frame-based pipelines tend to degrade~\cite{shi2023even}. More importantly, events capture scene motion during the temporal gaps between RGB frames, where conventional 4D reconstruction systems receive no measurements. Events alone, however, encode only changes in brightness and contain little absolute appearance information; event cameras also produce few or no measurements in static or weakly textured regions~\cite{gehrig2021ram,devulapally2024erf2d,bartolomei2025depthanyevent}. RGB images provide this missing contextual information. The two sensing modalities are therefore highly complementary, suggesting that their fusion could make 4D reconstruction more robust to rapid motion and challenging illumination while also enabling geometry to be recovered at a finer temporal resolution than the RGB frame rate alone allows. 

Event-based geometry estimation, however, has largely developed separately from this RGB-centric progress in 4D reconstruction. Most event-based work has instead focused on monocular depth estimation, progressing from recurrent encoder--decoder architectures~\cite{hidalgo2020e2depth} and RGB--event fusion networks~\cite{gehrig2021ram,devulapally2024erf2d} to more recent state-space model architectures~\cite{wang2026esdepth}. Several recent approaches also use cross-modal distillation from image-based depth foundation models to address the limited availability of dense ground-truth depth for event cameras~\cite{bartolomei2025depthanyevent,lee2026distile2d}. While these methods achieve strong depth estimation performance, they typically predict geometry independently in the coordinate frame of each input view. They do not jointly recover camera pose, maintain a consistent geometric scale over time, or disentangle camera ego-motion from independently moving objects---all of which are central requirements for 4D reconstruction. EAG3R~\cite{wu2026eag3r} remains the only prior work to achieve 4D reconstruction through event and RGB fusion. However, like MonST3R, it relies on a multi-stage pipeline that requires post-processing to align independently predicted pointmaps. RGB-based reconstruction methods have increasingly moved away from such multi-stage pipelines, as separating depth estimation and alignment can limit overall reconstruction accuracy. Our motivation for a single-stage architecture is primarily reconstruction accuracy rather than computational efficiency.
By fusing RGB and event features before jointly predicting depth, point maps, and camera pose, \namess allows complementary event information to inform both geometry and camera-motion estimation without requiring a separate post-hoc alignment stage. Furthermore, EAG3R is evaluated primarily under low-light conditions, leaving other challenging settings in which events can provide complementary information, such as fast motion and temporal aliasing, unexplored.

To this end, we propose \name\footnote{Code repository: \url{https://github.com/dulangaweerakoon/Neuro4D}.}, a feed-forward model for 4D reconstruction that combines RGB images with event measurements. Given a sequence of $N$ reconstruction time steps, \namess predicts a 3D pointmap at each time step using the corresponding event representation and the most recently captured RGB image. This formulation enables reconstruction at a higher temporal resolution than the RGB capture rate by exploiting event measurements between successive RGB frames. 


Training such a model is challenging because datasets containing synchronized RGB images, events, and ground-truth geometry are scarce. We address this limitation by adding synthetically generated events to existing RGB datasets that provide depth supervision. Combining these augmented datasets with real RGB--event datasets, we train a single network to jointly predict video depth, temporally indexed 3D pointmaps, and camera poses.

In summary, we make the following \textbf{key contributions}:

\begin{enumerate}[leftmargin=*, labelindent=0pt]
  \item \textbf{\namess for Event- and RGB-Based 4D Reconstruction:}
  We present \name, the first feed-forward event- and RGB-based 4D reconstruction model designed to accurately estimate scene geometry and motion under fast motion, temporal aliasing, and low-light conditions. EAG3R, the only prior work on event--RGB 4D reconstruction, requires a separate post-processing stage to temporally align pointmaps. In contrast, \namess performs 4D reconstruction through a single feed-forward architecture, achieving more accurate reconstruction. 
  \item \textbf{Synthetic Event, RGB, and Depth Datasets:}
  To address the scarcity of paired event, RGB, and depth datasets for training a foundational model such as \name, we propose an automated augmentation approach that synthesizes event representations from RGB
  videos using the v2e simulator~\cite{hu2021v2e}. Through this approach, we introduce five synthetic event, RGB, and depth datasets: N-PointOdyssey, N-Spring, N-TartanAir, N-Waymo, and N-Sintel, extending
  PointOdyssey~\cite{zheng2023point}, Spring~\cite{mehl2023spring,oei2026robustspring}, TartanAir~\cite{wang2020tartanair}, Waymo~\cite{waymo}, and Sintel~\cite{sintel}, respectively. We use N-Sintel for evaluation and the remaining four datasets to train \name, consistent with prior RGB-based 4D reconstruction methods \cite{wang2024dust3r} that primarily use Sintel as an evaluation dataset. These datasets will
  be publicly released.
  \item \textbf{Performance of \name:}
  We evaluate \namess on three complementary 4D reconstruction tasks: (a) monocular depth estimation, (b) video depth estimation, and (c) camera pose estimation. Across these tasks, we primarily examine three
  known failure modes of conventional RGB cameras: (a) fast object motion, (b) temporal aliasing, and (c) low-light conditions. \namess achieves superior reconstruction accuracy under these conditions, improving threshold accuracy by 10.11\%, 23.27\%, and 1.53--4.66\% compared with prior state-of-the-art models under fast object motion, temporal aliasing at $F/8$, and low-light conditions, respectively.
\end{enumerate}
\section{Related Work}
\label{sec:related}

Prior work relevant to \namess spans monocular depth estimation and video depth estimation.
\vspace{-0.1in}
\paragraph{Monocular Depth Estimation.} Single-image depth models applied independently to videos often exhibit temporal flickering and scale drift~\cite{ke2025rollingdepth}, motivating temporally consistent extensions that retain depth as the primary output.

Video extensions follow three broad strategies. Diffusion-based approaches use fine-tuned image-to-video diffusion, cross-frame context sharing, or training-free guidance to mitigate sliding-window drift~\cite{hu2025depthcrafter,dong2025depthsync}. Feed-forward approaches add lightweight spatio-temporal heads, flow-based feature propagation, and temporal embeddings to single-image backbones~\cite{chen2025vda,feiden2026online}. Model-agnostic stabilizers such as NVDS+~\cite{wang2024nvds} and PRIDEV~\cite{xu2025pridev} provide plug-and-play temporal consistency.

Event cameras provide an alternative temporal signal, either replacing or complementing RGB. E2Depth~\cite{hidalgo2020e2depth} predicts dense depth directly from events using a recurrent architecture. Because events lack absolute appearance and are sparse in static or weakly textured regions, several methods fuse them with RGB: RAM~\cite{gehrig2021ram} performs asynchronous recurrent fusion, ER-F2D~\cite{devulapally2024erf2d} jointly attends over event and RGB tokens, EVEN~\cite{shi2023even} targets adverse illumination, and EF-SAT~\cite{arigela2026efsat} learns fusion without dense ground-truth depth.

In a complementary sensing setting, NeuroLiDAR~\cite{rathnayake2026neurolidar} fuses events with temporally sparse LiDAR depth maps to extrapolate depth between captures and adapt the sensing rate to scene dynamics.

The scarcity of dense event-depth supervision has also motivated cross-modal distillation. Depth AnyEvent~\cite{bartolomei2025depthanyevent} transfers dense proxy supervision from a vision foundation model, while Distil-E2D~\cite{lee2026distile2d} combines this with sparse LiDAR. Other methods tailor architectures to sparse asynchronous events, including state-space models such as ESDepth~\cite{wang2026esdepth}, EDE-Distill~\cite{hu2025ededistill}, and GLU-Net~\cite{wu2026glunet}. Despite these advances, both RGB-only and event-based monocular depth methods predict depth without jointly recovering the camera trajectory or maintaining a globally consistent 3D coordinate system.
\vspace{-0.1in}
\paragraph{Video Depth Estimation.} Video depth estimation, the setting considered in our work, jointly recovers scene geometry and camera motion, typically as per-frame depth or pointmaps in a consistent 3D coordinate system. DUSt3R~\cite{wang2024dust3r} directly regresses dense pointmaps from uncalibrated, unposed image pairs, estimating camera parameters, depth, and correspondences from a shared representation. MASt3R~\cite{leroy2024mast3r} adds a dense matching head, Spann3R~\cite{wang2025spann3r} replaces optimization-based multi-view alignment with spatial memory, and VGGT~\cite{wang2025vggt} uses a single feed-forward transformer to infer cameras, depth, pointmaps, and 3D tracks from many views.

This formulation has also been extended to dynamic scenes. MonST3R~\cite{zhang2025monst3r} adapts DUSt3R through dynamic-scene fine-tuning. C4D~\cite{wang2025c4d} adds optical flow and long-term tracking. Track3R~\cite{park2026track3r} predicts pointmaps together with separate object- and camera-motion trajectories. For streaming settings or larger sets of views, CUT3R~\cite{wang2025cut3r} and STream3R~\cite{lan2026stream3r} use persistent state and causal attention, respectively. Mem4D~\cite{cai2026mem4d} combines short- and long-term memory. Fast3R~\cite{yang2025fast3r} processes many views in one forward pass. PAGE-4D~\cite{page4d} extends VGGT with dynamics-aware masking for pose and geometry.

A key distinction is whether pointmap prediction and multi-view alignment are solved jointly or separately. DUSt3R~\cite{wang2024dust3r}, MonST3R~\cite{zhang2025monst3r}, and MASt3R~\cite{leroy2024mast3r} operate pairwise and rely on a separate optimization-based alignment stage. EAG3R~\cite{wu2026eag3r}, the only prior event-based pointmap reconstruction method, follows the same MonST3R-based two-stage design and is evaluated primarily under low-light conditions. In contrast, VGGT~\cite{wang2025vggt}, Fast3R~\cite{yang2025fast3r}, STream3R~\cite{lan2026stream3r}, and PAGE-4D~\cite{page4d} are feed-forward and single-stage.

\namess differs along two axes. First, unlike DUSt3R, MonST3R, MASt3R, and EAG3R, \namess performs 4D reconstruction in a single feed-forward architecture without a separate global alignment stage. Second, unlike VGGT, Fast3R, STream3R, PAGE-4D, and other RGB-only methods, \namess incorporates events alongside RGB frames. At each time step, it predicts a pointmap from an event representation and the most recent RGB image, enabling 4D reconstruction with higher fidelity. We evaluate this capability under rapid motion, temporal aliasing, and low-light illumination.

\section{Methodology}
\label{sec:method}

\begin{figure*}
    \centering
    \includegraphics[width=0.99\linewidth]{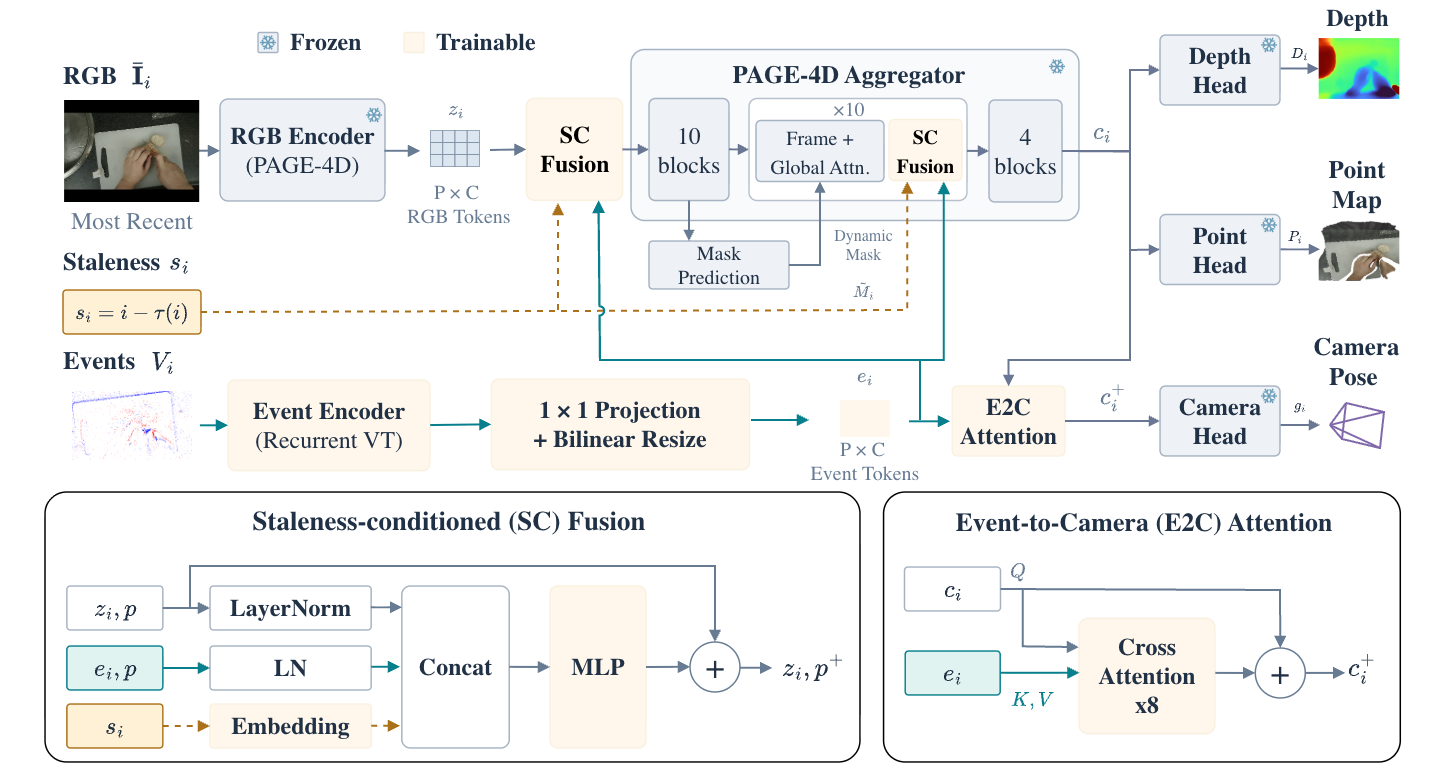}
\caption{\textbf{Overview of \name.}
  (a) A frozen PAGE-4D RGB encoder processes the latest available image, while a recurrent event encoder provides features at every reconstruction time step. Event features are projected and resized to the RGB
  token grid, then injected through eleven staleness-conditioned residual adapters: one before aggregation and one in each of the ten middle blocks.
  (b) Each adapter concatenates normalized RGB and event features with a learned embedding of RGB staleness and predicts a tokenwise residual using an MLP.
  (c) Eight-head cross-attention updates the final camera token using spatial event features before pose prediction.}
  \label{fig:event4d_architecture}
  \vspace{-0.2in}
\end{figure*}

\paragraph{Problem Formulation:} We illustrate the proposed \namess architecture in Figure~\ref{fig:event4d_architecture}. We consider a sequence of $N$ reconstruction time steps. At time step $i$, the model receives the most recently captured RGB image $\bar{\mathbf{I}}_i \in \mathbb{R}^{3\times H\times W}$ and an event voxel $\mathbf{V}_i \in \mathbb{R}^{5\times H\times W}$. Each voxel aggregates signed brightness-change measurements into five temporal bins over the event window associated with timestamp $j$ as follows. An asynchronous event stream over the time interval $(t, t+\Delta)$ is defined as
$\mathcal{E}_{(t, t+\Delta)} = \{e_j = (p_j, x_j, y_j, t_j)\}_{j=0}^{M},$
where $p_j \in \{-1,1\}$ denotes the event polarity corresponding to an increase or decrease in brightness, $(x_j, y_j) \in \mathbb{R}^{H \times W}$ represents the pixel coordinates, and $t_j$ denotes the event timestamp.

The event stream is converted into a voxel grid representation~\cite{zhu2019unsupervised} by accumulating events within each temporal bin as
\begin{equation}
V(b,x,y)=
\sum_{e_j \in \mathcal{E}_{(t,t+\Delta)}} p_j\,
\mathbf{1}\!\left\{
\begin{gathered}
b=\left\lfloor B\frac{t_j-t}{\Delta}\right\rfloor,\\[-2pt]
x=x_j,\quad y=y_j
\end{gathered}
\right\},
\label{eq:voxel}
\end{equation}
where $\mathbf{1}\{\cdot\}$ is the indicator function and $B=5$ is the number of temporal bins.

Event windows remain available at every reconstruction step, independently of the RGB capture rate. We assume that preprocessing places the two modalities on a common spatial grid.

Let $\tau(i)$ denote the index of the latest RGB capture available at step $i$. We define a stale RGB input as $\bar{\mathbf{I}}_i = \mathbf{I}_{\tau(i)}$  and its \emph{staleness} at step $i$ as $s_i = i-\tau(i)$.

Thus, $s_i=0$ denotes a fresh RGB observation, while $s_i>0$ denotes a repeated image. Given $\{(\bar{\mathbf{I}}_i,\mathbf{V}_i,s_i)\}_{i=1}^{N}$, our objective is to predict camera pose $\mathbf{g}_i$, depth $\mathbf{D}_i$, and a 3D point map $\mathbf{P}_i$ at every reconstruction time step, including those without a new RGB capture.
\vspace{-0.1in}
\paragraph{RGB Feature Backbone.} We use the pretrained RGB encoder from PAGE-4D without modification and keep its parameters frozen. The encoder maps each input RGB image to a grid of $P$ spatial tokens with feature dimension $C$, which are then fused with the corresponding event features.
\vspace{-0.1in}
\paragraph{Event Feature Backbone.} We encode event voxels using a compact recurrent vision transformer (RVT) ~\cite{rvt}, initialized from its pretrained weights. The encoder combines spatial feature extraction with recurrent state updates to capture motion across successive event windows. We extract a 192-channel feature map at $1/16$ spatial resolution and project it to the RGB token dimension $C$ using a $1\times1$ convolution. We then bilinearly resample the features to the RGB token grid and flatten them to obtain event tokens $\mathbf{e}_i \in \mathbb{R}^{P\times C}$. The resulting event features match the RGB tokens in spatial grid size and feature dimension, enabling tokenwise fusion.
\vspace{-0.1in}
\paragraph{Staleness-Conditioned Residual Fusion.}
To capture the gradual divergence of a scene from a captured RGB image, we condition event fusion explicitly on RGB staleness. At fusion site $\ell$, a learned lookup table embeds the capped staleness into a 64-dimensional vector, $\mathbf{d}_i^{\ell} = \operatorname{Embed}_{\ell}\bigl(\min(s_i,16)\bigr)
    \in\mathbb{R}^{64}$.


For RGB token $\mathbf{z}_{i,p}^{\ell}$ at spatial position $p$, the adapter predicts
\begin{equation}
\begin{aligned}
\boldsymbol{\Delta}_{i,p}^{\ell}
&= \operatorname{MLP}_{\ell}\!\left(
\left[
\operatorname{LN}(\mathbf{z}_{i,p}^{\ell})
\,\Vert\,\operatorname{LN}(\mathbf{e}_{i,p})
\,\Vert\,\mathbf{d}_i^{\ell}
\right]\right),\\
\mathbf{z}_{i,p}^{\ell}
&\leftarrow \mathbf{z}_{i,p}^{\ell}
+\boldsymbol{\Delta}_{i,p}^{\ell}.
\end{aligned}
\label{eq:event_fusion}
\end{equation}
Here, $\operatorname{LN}$ denotes layer normalization, $\Vert$ denotes channel concatenation, and the MLP consists of two linear layers separated by GELU. The staleness embedding is shared across spatial positions within a frame. Fusion operates on corresponding grid positions, without additional cross-attention over spatial tokens.

We apply this adapter once before the first aggregation block and once after global attention in each of the ten middle blocks, giving eleven independently parameterized fusion modules. The input adapter supplies event-conditioned features to the initial frozen blocks, while the intermediate adapters update the representation as cross-frame information is aggregated. Each adapter has its own staleness embedding and MLP.
\vspace{-0.1in}
\paragraph{Event-to-Camera Attention.}

Spatial event fusion contributes to camera pose estimation through the frozen aggregator. To additionally provide the camera head with direct access to event features, we update each frame's camera token after the final aggregation block using residual cross-attention:
  \begin{equation}
      \mathbf{c}_i^{+}
      = \mathbf{c}_i
      + \operatorname{MHA}_{\phi}
        \bigl(Q=\mathbf{c}_i,\ K=\mathbf{e}_i,\ V=\mathbf{e}_i\bigr),
      \label{eq:event_camera}
  \end{equation}
where the camera token $\mathbf{c}_i$ serves as the query and the event tokens $\mathbf{e}_i$ serve as keys and values. The eight-head attention module aggregates spatial event features to refine the camera representation before pose prediction.

The updated token $\mathbf{c}_i^{+}$ replaces $\mathbf{c}_i$ in the output token sequence. We retain PAGE-4D's pretrained camera, depth, and point-map heads without modification and keep their parameters frozen. The camera head predicts pose from the updated camera token, while the depth and point-map heads operate on patch tokens enriched by the spatial fusion modules described earlier.
\vspace{-0.1in}
\paragraph{Training Datasets.} To address the scarcity of paired event, RGB, and depth datasets for training \name, we use a combination of synthetic and real event datasets and train on seven datasets with geometry and camera-pose supervision. These comprise four synthetic event datasets---N-PointOdyssey, N-Spring, N-TartanAir, and N-Waymo---extending PointOdyssey~\cite{zheng2023point}, Spring~\cite{mehl2023spring,oei2026robustspring}, TartanAir~\cite{wang2020tartanair}, and Waymo~\cite{waymo}, respectively, and three real event datasets: EVIMO~\cite{evimo}, DSEC~\cite{gehrig2021dsec}, and EventKitchen~\cite{eventkitchen}. Together, these datasets cover diverse camera and object motion patterns: trajectories derived from real videos in N-PointOdyssey, cinematic camera motion in N-Spring, simulated navigation trajectories in N-TartanAir, vehicle-mounted motion in N-Waymo and DSEC, indoor camera motion alongside independently moving objects in EVIMO, and head-mounted egocentric motion during cooking in EventKitchen.

We generate the four synthetic event datasets using v2e~\cite{hu2021v2e}, processing each sequence once at its native image resolution with a shared configuration across all four datasets. We first apply SuperSloMo~\cite{jiang2018super} video interpolation to increase the temporal sampling rate by a factor of five, providing the event emulator with intermediate intensity observations between consecutive source frames. We then use the standard v2e configuration to generate raw timestamped event streams, which are converted into a five-bin voxel grid representation, as defined in Eq.~\ref{eq:voxel}. The same voxel grid representation is used for both synthetic and real events.

Combining synthetic and real event datasets provides \namess with sufficient training samples to learn a foundational representation of 4D geometry from events and RGB and adapt to real-world sensor artifacts and errors.
\vspace{-0.1in}
\paragraph{Training Objective.}

We retain the depth, point-map, and absolute camera pose losses from VGGT/PAGE-4D without modification, denoted by $\mathcal{L}_{\mathrm{depth}}$, $\mathcal{L}_{\mathrm{point}}$, and $\mathcal{L}_{\mathrm{camera}}$, respectively. We additionally introduce relative-pose supervision over multiple temporal strides and a translation-direction term to explicitly constrain camera motion between frames.

 To complement absolute camera pose supervision, we penalize relative-motion errors over temporal strides $\mathcal{K}=\{1,2,4,8\}$. For world-to-camera extrinsics $[\mathbf{R}_i\mid\mathbf{t}_i]$, the relative
  transformation from frame $i-k$ to frame $i$ is
  \begin{equation}
      \mathbf{R}_{i,\mathrm{rel}}^{(k)}
      = \mathbf{R}_i\mathbf{R}_{i-k}^{\top},
      \qquad
      \mathbf{t}_{i,\mathrm{rel}}^{(k)}
      = \mathbf{t}_i
      -\mathbf{R}_{i,\mathrm{rel}}^{(k)}\mathbf{t}_{i-k}.
  \end{equation}
  We compare these transformations with the ground-truth transformations using element-wise $L_1$ penalties:
  \begin{equation}
      \mathcal{L}_{\mathrm{rel}}
      ={}
      \left\langle
          \left|
          \mathbf{t}_{i,\mathrm{rel}}^{(k)}
          -\hat{\mathbf{t}}_{i,\mathrm{rel}}^{(k)}
          \right|
      \right\rangle_{i,k}
      +
      \left\langle
          \left|
          \mathbf{R}_{i,\mathrm{rel}}^{(k)}
          -\hat{\mathbf{R}}_{i,\mathrm{rel}}^{(k)}
          \right|
      \right\rangle_{i,k}
  \end{equation}
  where the brackets denote averaging over valid frame pairs, temporal strides, and vector or matrix entries. Using multiple strides constrains camera motion across both short and long temporal intervals. 

  We also introduce a cosine loss on consecutive-frame translations to
  supervise direction independently of magnitude:
  \begin{equation}
      \mathcal{L}_{\mathrm{dir}}
      =
      \left\langle
          1-
          \frac{
              \mathbf{t}_{i,\mathrm{rel}}^{(1)}
              \cdot
              \hat{\mathbf{t}}_{i,\mathrm{rel}}^{(1)}
          }{
              \lVert\mathbf{t}_{i,\mathrm{rel}}^{(1)}\rVert_2
              \lVert\hat{\mathbf{t}}_{i,\mathrm{rel}}^{(1)}\rVert_2
          }
      \right\rangle_{i\in\mathcal{M}}.
  \end{equation}
  Here, $\mathcal{M}$ contains frame pairs whose ground-truth displacement exceeds a small fraction of the batch's median displacement, excluding pairs with negligible motion. We optimize the following weighted sum:
  $
      \mathcal{L}
      = \mathcal{L}_{\mathrm{depth}}
      + \mathcal{L}_{\mathrm{point}}
      + 5\mathcal{L}_{\mathrm{camera}}
      + 25\mathcal{L}_{\mathrm{rel}}
      + 0.0475\mathcal{L}_{\mathrm{dir}}$.

  

We retain the original PAGE-4D/VGGT weights for the depth, point, and camera losses, and select the weights of the two added terms by matching their contributions to the existing objective. Specifically, we set the relative-pose weight to 25 to avoid the negligible contribution observed at 5 and trajectory degradation observed at 100, and scale the larger-magnitude direction loss by 0.0475 to provide meaningful supervision without dominating the objective.

\paragraph{Training Setup.} We optimize only the recurrent event encoder and its projection, the eleven residual fusion modules, and the event-to-camera attention module, keeping all remaining parameters frozen at their pretrained PAGE-4D values. We train \namess for eight epochs using AdamW with weight decay $0.01$ and gradient clipping at $1$. The learning rate increases linearly from $10^{-6}$ to $2\times10^{-4}$ over the first $5\%$ of training, then follows a cosine decay to $10^{-6}$. During training, we simulate stale RGB by randomly sampling a hold factor $k\in\{1,2,4,8\}$ per clip, retaining every $k$-th RGB frame and repeating it until the next capture while keeping events at full rate. Staleness (frames since the last RGB capture, from $0$ to $k-1$) is provided to the fusion adapters through a learned embedding. We retain PAGE-4D's depth, point, and camera loss weights and select the relative-pose and direction weights based on measured loss magnitudes to balance their contributions to the objective.



\section{Results}
\label{sec:results}
\vspace{-0.1in}
\paragraph{Evaluation Datasets.} We evaluate \namess on five datasets providing image sequences and reference depth: DSEC~\cite{gehrig2021dsec}, EventKitchen~\cite{eventkitchen}, N-Sintel (synthetically generated from Sintel~\cite{sintel}), MVSEC~\cite{mvsec}, and EVIMO~\cite{evimo}, with recorded event streams available for all except N-Sintel. DSEC and MVSEC include outdoor driving sequences with LiDAR-derived depth and variations in camera motion, illumination, and scene content. EVIMO contains indoor recordings with independently moving objects for evaluating slow and fast object motion, while EventKitchen captures egocentric cooking activities with camera motion and close-range object interactions. Sintel comprises synthetic animated-film sequences with ground-truth depth, complex camera trajectories, and non-rigid scene motion. For N-Sintel, we synthesize events from Sintel's RGB sequences using the procedure in Section~\ref{sec:method} and aggregate them into event voxels temporally aligned with the corresponding image frames. All results use held-out test splits excluded from training \name. 


\noindent\textbf{Evaluation Tasks and Metrics.} Following prior 4D reconstruction methods such as PAGE-4D, we evaluate \namess on three tasks: monocular depth estimation, video depth estimation, and camera pose estimation. For both depth estimation tasks, we report absolute relative error (AbsRel) and threshold accuracy ($\delta < 1.25$). For camera pose estimation, we report absolute trajectory error (ATE) and the translational and rotational relative pose errors (RPE$_{\mathrm{trans}}$ and RPE$_{\mathrm{rot}}$, respectively). We additionally evaluate depth-derived moving-object geometry and temporal accuracy using ground-truth correspondences and one scale factor per sequence, without per-frame refitting. Relative 3D error (Rel3D) measures point-position error relative to the ground-truth distance from the camera:
$\|\hat{X}_t-X_t\|_2/\|X_t\|_2$. For corresponding points in consecutive frames, we define coordinate changes as $f=X_{t+1}-X_t$ and $\hat{f}=\hat{X}_{t+1}-\hat{X}_t$.
End-point error (EPE) measures $\|\hat{f}-f\|_2$ in millimetres; we report its normalized form, $\sum\|\hat{f}-f\|_2/\sum\|f\|_2$, over valid correspondences. These changes are computed in the respective camera frames and therefore include both object motion and camera ego-motion.

\begin{table*}
  \centering
  \caption{Video and monocular depth estimation on five datasets. Lower is better for AbsRel. Higher is better for $\delta < 1.25$. The frame rate is set to the original rate $F$. Best results are in bold.}
  \label{tab:video_depth}
  \setlength{\tabcolsep}{1.5pt}
  \resizebox{\textwidth}{!}{%
  \begin{tabular}{l*{5}{rr}}
    \toprule
    & \multicolumn{2}{c}{DSEC}
    & \multicolumn{2}{c}{EventKitchen}
    & \multicolumn{2}{c}{N-Sintel}
    & \multicolumn{2}{c}{MVSEC}
    & \multicolumn{2}{c}{EVIMO} \\
    \cmidrule(lr){2-3}\cmidrule(lr){4-5}\cmidrule(lr){6-7}\cmidrule(lr){8-9}\cmidrule(lr){10-11}
    Model
    & AbsRel $\downarrow$ & $\delta < 1.25$ $\uparrow$
    & AbsRel $\downarrow$ & $\delta < 1.25$ $\uparrow$
    & AbsRel $\downarrow$ & $\delta < 1.25$ $\uparrow$
    & AbsRel $\downarrow$ & $\delta < 1.25$ $\uparrow$
    & AbsRel $\downarrow$ & $\delta < 1.25$ $\uparrow$ \\
    \midrule
    \multicolumn{11}{c}{\textit{Video Depth Estimation (Scale \& shift)}} \\
    \midrule
    CUT3R \cite{wang2025cut3r}
    & 0.244 & 0.535 & 0.214 & 0.638 & 0.534 & 0.558 & 0.526 & 0.306 & 0.309 & 0.523 \\
    VGGT \cite{wang2025vggt}
    & 0.151 & 0.793 & 0.173 & 0.726 & 0.261 & 0.639 & 0.495 & 0.253 & 0.472 & 0.470 \\
    MonST3R \cite{zhang2025monst3r}
    & 0.211 & 0.710 & 0.198 & 0.676 & 0.360 & 0.489 & \textbf{0.344} & \textbf{0.433} & 0.397 & 0.443 \\
    MASt3R \cite{leroy2024mast3r}
    & 0.208 & 0.721 & 0.210 & 0.696 & 0.480 & 0.517 & 0.404 & 0.342 & 0.360 & 0.433 \\
    PAGE-4D \cite{page4d}
    & $0.078$ & $0.940$
    & $0.135$ & $0.807$
    & 0.212 & \textbf{0.763} & 0.486 & 0.250 & 0.229 & 0.768 \\
    \namess (Ours)
    & \textbf{0.047} & \textbf{0.977}
    & \textbf{0.117} & \textbf{0.867}
    & \textbf{0.197} & 0.735
    & 0.451 & 0.251
    & \textbf{0.125} & \textbf{0.828} \\
    \midrule
    \multicolumn{11}{c}{\textit{Monocular Depth Estimation}} \\
      \midrule
      CUT3R \cite{wang2025cut3r}
      & 0.182 & 0.692
      & 0.163 & 0.755
      & 0.458 & 0.594
      & 0.367 & 0.363
      & 0.120 & 0.841 \\
      VGGT \cite{wang2025vggt}
      & 0.063 & 0.966
      & 0.122 & 0.847
      & 0.269 & 0.697
      & 0.481 & 0.257
      & 0.131 & 0.836 \\
      MonST3R \cite{zhang2025monst3r}
      & 0.171 & 0.715
      & 0.153 & 0.771
      & 0.328 & 0.571
      & 0.267 & 0.523
      & 0.154 & 0.800 \\
      MASt3R \cite{leroy2024mast3r}
      & 0.170 & 0.717
      & 0.144 & 0.788
      & 0.349 & 0.602
      & 0.301 & 0.451
      & 0.169 & 0.808 \\
      Depth AnyEvent \cite{Bartolomei_2025_ICCV} & 0.442 & 0.374 &
      0.289 & 0.560
      & 0.550 & 0.354
      & \textbf{0.241} & \textbf{0.602}
      & 0.332 & 0.470 \\
      PAGE-4D \cite{page4d}
      & 0.064 & 0.958
      & 0.132 & 0.825
      & 0.256 & \textbf{0.754}
      & 0.437 & 0.280
      & 0.119 & 0.858 \\
      \namess (Ours)
      & \textbf{0.045} & \textbf{0.979}
      & \textbf{0.112} & \textbf{0.879}
      & \textbf{0.231} & 0.737
      & 0.453 & 0.251
      & \textbf{0.048} & \textbf{0.927} \\
      \bottomrule
  \end{tabular}%
  }
  \vspace{-0.1in}
\end{table*}
\vspace{-0.1in}
\paragraph{Video Depth Estimation.} Following prior work~\cite{zhang2025monst3r,page4d}, we evaluate video depth across all five datasets, with \namess achieving lower AbsRel than pretrained PAGE-4D (Table~\ref{tab:video_depth}). The matched-training ablation in Table~\ref{tab:ablations_dsec_eventkitchen} further shows 37.33\% and 10.00\% lower video-depth AbsRel on DSEC and EventKitchen, respectively, supporting a benefit from event-guided reconstruction beyond additional training.

\noindent\textbf{Monocular Depth Estimation.} Following prior work~\cite{zhang2025monst3r,page4d}, we also evaluate \namess on monocular depth estimation. Table~\ref{tab:video_depth} shows that \namess achieves the lowest AbsRel and highest threshold accuracy on DSEC, EventKitchen, and EVIMO, outperforming PAGE-4D and Depth AnyEvent~\cite{bartolomei2025depthanyevent}.


  \newsavebox{\evimoMotionPlots}
\begin{figure*}[!t]
    \centering
    \sbox{\evimoMotionPlots}{%
        \begin{minipage}[t]{0.20\textwidth}
            \vspace{0pt}
            \centering
            \captionsetup{type=figure,skip=3pt}
\begin{subfigure}[t]{\linewidth}
              \centering
              \includegraphics[width=\linewidth]{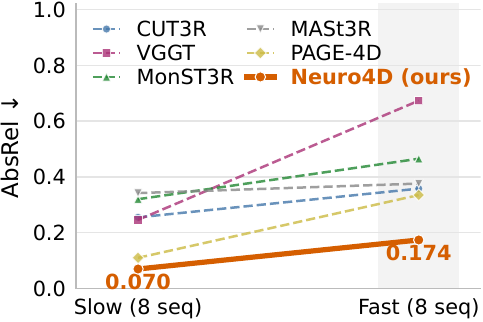}
              \caption{AbsRel $\downarrow$.}
              \label{fig:evimo_absrel}
          \end{subfigure}
\par\medskip
          \begin{subfigure}[t]{\linewidth}
              \centering
              \includegraphics[width=\linewidth]{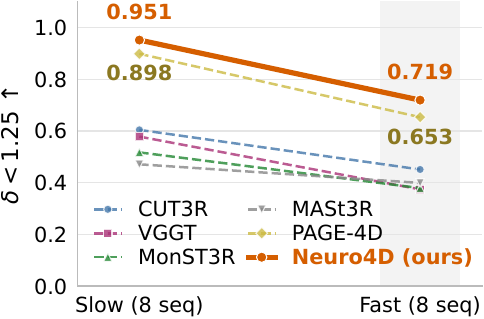}
              \caption{$\delta < 1.25$ $\uparrow$.}
              \label{fig:evimo_delta}
          \end{subfigure}

          \caption{Reconstruction accuracy on the EVIMO slow-
          and fast-motion subsets (8 sequences each).}
          \label{fig:evimo_motion}
        \end{minipage}%
    }
    \begin{minipage}[t]{0.78\textwidth}
        \vspace{0pt}
        \centering
        \captionsetup{type=table,skip=3pt}
    \caption{Camera pose estimation on N-Sintel, MVSEC and EVIMO. The frame rate is set to the original rate $F$. Lower is better for all metrics. Best results among the reported methods
    are in bold.}
    \label{tab:camera_pose}
    \setlength{\tabcolsep}{3pt}
    \resizebox{\linewidth}{!}{%
    \begin{tabular}{l*{3}{rrr}}
      \toprule
      & \multicolumn{3}{c}{N-Sintel}
      & \multicolumn{3}{c}{MVSEC}
      & \multicolumn{3}{c}{EVIMO} \\
      \cmidrule(lr){2-4}\cmidrule(lr){5-7}\cmidrule(lr){8-10}
      Model
      & ATE $\downarrow$ & RPE$_{\mathrm{trans}}$ $\downarrow$ & RPE$_{\mathrm{rot}}$ $\downarrow$
      & ATE $\downarrow$ & RPE$_{\mathrm{trans}}$ $\downarrow$ & RPE$_{\mathrm{rot}}$ $\downarrow$
      & ATE $\downarrow$ & RPE$_{\mathrm{trans}}$ $\downarrow$ & RPE$_{\mathrm{rot}}$ $\downarrow$ \\
      \midrule
      CUT3R
      & 0.198 & 0.071 & 0.639
      & 0.370 & 0.042 & 0.835
      & 0.113 & 0.035 & 4.844 \\
      VGGT
      & 0.175 & \textbf{0.061} & \textbf{0.482}
      & 0.486 & 0.097 & 5.999
      & 0.055 & 0.035 & 4.878 \\
      MonST3R
      & \textbf{0.088} & 0.079 & 2.208
      & 0.074 & 0.065 & 2.530
      & 0.036 & 0.037 & 7.804 \\
      MASt3R
      & 0.089 & 0.075 & 7.279
      & \textbf{0.068} & 0.066 & 3.551
      & 0.042 & 0.037 & 8.962 \\
      PAGE-4D
      & 0.179 & 0.070 & 0.547
      & 0.298 & 0.098 & 3.165
      & 0.049 & 0.036 & 5.003 \\
      \namess (Ours)
      & 0.225 & 0.094 & 0.844
      & 0.552 & \textbf{0.040} & \textbf{0.523}
      & \textbf{0.034} & \textbf{0.031} & \textbf{2.366} \\
      \bottomrule
    \end{tabular}%
    }

        \par\medskip
        \captionsetup{type=figure,skip=3pt}
\begin{subfigure}[t]{0.24\linewidth}
\includegraphics[width=\linewidth]{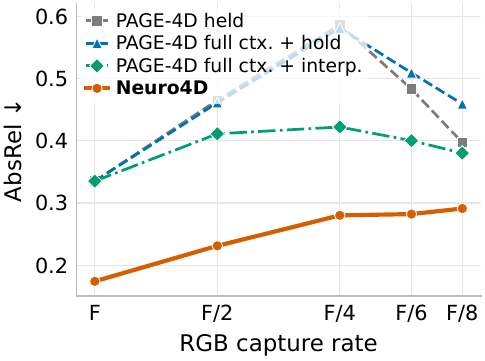}
\caption{Fast: AbsRel.}
\end{subfigure}\hfill
\begin{subfigure}[t]{0.24\linewidth}
\includegraphics[width=\linewidth]{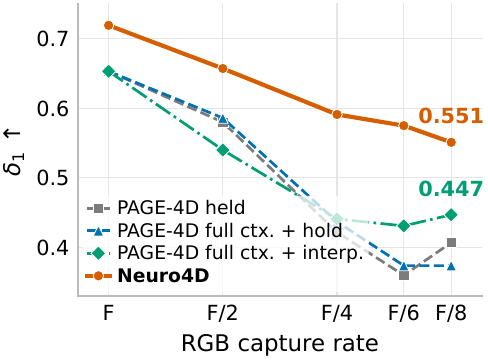}
\caption{Fast: $\delta < 1.25$.}
\end{subfigure}\hfill
\begin{subfigure}[t]{0.24\linewidth}
\includegraphics[width=\linewidth]{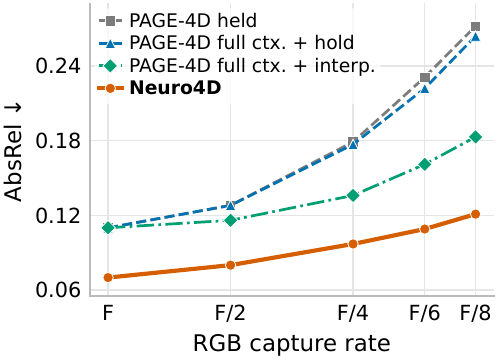}
\caption{Slow: AbsRel.}
\end{subfigure}\hfill
\begin{subfigure}[t]{0.24\linewidth}
\includegraphics[width=\linewidth]{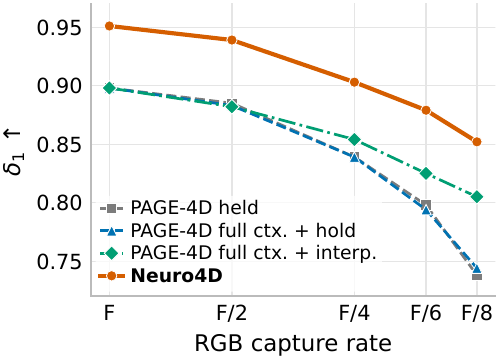}
\caption{Slow: $\delta<1.25$.}
\end{subfigure}
\caption{Video depth accuracy on EVIMO's fast- and slow-motion subsets. PAGE-4D held repeats captured RGB inputs. Full-context PAGE-4D processes every RGB frame at the original rate, then repeats the latest captured-frame depth (+ hold) or interpolates captured-frame depths using future frames (+ interp.).}
\label{fig:evimo_rgb_fps}
    \end{minipage}\hfill
    \usebox{\evimoMotionPlots}
\vspace{-0.2in}
\end{figure*}
\noindent\textbf{Camera Pose Estimation.} \namess achieves the best values in five of nine dataset--metric comparisons (Table~\ref{tab:camera_pose}). On EVIMO, \namess achieves an ATE of 0.034, RPE$_{\mathrm{trans}}$ of 0.031, and RPE$_{\mathrm{rot}}$ of 2.366. On MVSEC, \name{} substantially improves relative translation and rotation accuracy, although its ATE is higher than PAGE-4D. On N-Sintel, VGGT and PAGE-4D outperform \name{} across all three pose metrics, potentially due to inaccuracies introduced by synthetic events generated using v2e. Unlike N-Sintel, both MVSEC and EVIMO contain real event measurements, on which \name{} achieves superior relative pose accuracy.
\\
\noindent\textbf{Fast vs. Slow Motion 4D Reconstruction.} The finite RGB frame rate limits the capture of rapid object motion, constraining RGB-based 4D reconstruction of scene geometry over time. We evaluate \namess separately for video depth on EVIMO's fast- and slow-motion subsets (Figure~\ref{fig:evimo_motion}). While all methods exhibit higher depth estimation error under fast motion, \namess achieves the lowest AbsRel in both subsets. On fast-motion sequences, threshold accuracy increases from 0.653 for PAGE-4D to 0.719 for \name, a 10.11\% relative improvement (Figure~\ref{fig:evimo_delta}).


  \begin{figure}[t]
    \centering
\begingroup
            \captionsetup{type=table,skip=3pt}
            \caption{Video depth estimation on MVSEC nighttime
            sequences. EAG3R results are taken from the original publication, as its implementation is not publicly available. Best results are in bold.}
            \label{tab:mvsec_night_depth}

            \setlength{\tabcolsep}{2pt}
            \renewcommand{\arraystretch}{0.95}
            \resizebox{\linewidth}{!}{%
                \begin{tabular}{@{}l*{3}{rr}@{}}
                    \toprule
                    & \multicolumn{2}{c}{Night1}
                    & \multicolumn{2}{c}{Night2}
                    & \multicolumn{2}{c}{Night3} \\
                    \cmidrule(lr){2-3}
                    \cmidrule(lr){4-5}
                    \cmidrule(lr){6-7}
                    Method
                    & AbsRel $\downarrow$ & $\delta_1 \uparrow$
                    & AbsRel $\downarrow$ & $\delta_1 \uparrow$
                    & AbsRel $\downarrow$ & $\delta_1 \uparrow$ \\
                    \midrule
                    DUSt3R
                    & 0.407 & 0.393
                    & 0.415 & 0.384
                    & 0.463 & 0.335 \\
                    MonST3R
                    & 0.370 & 0.373
                    & 0.309 & 0.469
                    & 0.317 & 0.453 \\
                    VGGT
                    & 0.423 & 0.523
                    & 0.281 & 0.598
                    & 0.288 & 0.645 \\
                    PAGE4D
                    & 0.440 & 0.537
                    & 0.301 & 0.583
                    & 0.279 & 0.655 \\
                    EAG3R
                    & 0.353 & 0.491
                    & 0.307 & 0.518
                    & 0.288 & 0.533 \\
                    \namess (Ours)
                    & \textbf{0.317} & \textbf{0.562}
                    & \textbf{0.256} & \textbf{0.612}
                    & \textbf{0.237} & \textbf{0.665} \\
                    \bottomrule
                \end{tabular}%
            }
            \endgroup

    \par\medskip
    \captionsetup{type=figure,skip=3pt}
\begin{subfigure}[t]{0.49\linewidth}
        \centering
        \includegraphics[width=\linewidth]{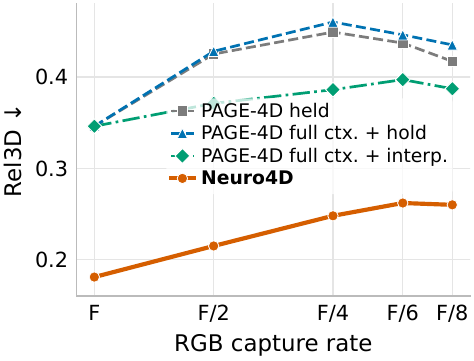}
        \caption{Fast: Rel3D $\downarrow$.}
        \label{fig:evimo_fast_rel3d}
    \end{subfigure}\hfill
    \begin{subfigure}[t]{0.49\linewidth}
        \centering
        \includegraphics[width=\linewidth]{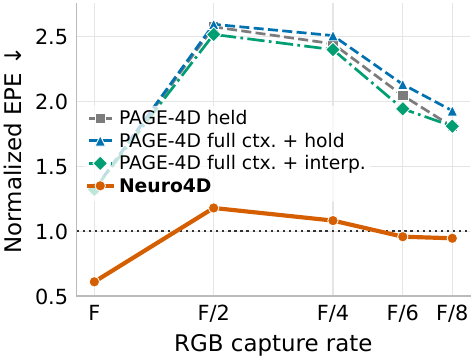}
        \caption{Fast: norm. EPE $\downarrow$.}
        \label{fig:evimo_fast_normalized_epe}
    \end{subfigure}
\par\medskip
    \begin{subfigure}[t]{0.49\linewidth}
        \centering
        \includegraphics[width=\linewidth]{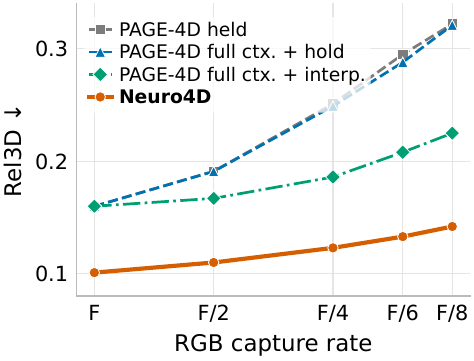}
        \caption{Slow: Rel3D $\downarrow$.}
        \label{fig:evimo_slow_rel3d}
    \end{subfigure}\hfill
    \begin{subfigure}[t]{0.49\linewidth}
        \centering
        \includegraphics[width=\linewidth]{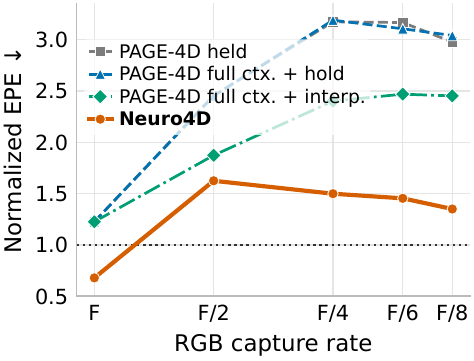}
        \caption{Slow: norm. EPE $\downarrow$.}
        \label{fig:evimo_slow_normalized_epe}
    \end{subfigure}

    \caption{\textbf{Moving-object geometry and temporal accuracy
    under sparse RGB capture.}
    We evaluate relative 3D error and normalized EPE on EVIMO's fast- and slow-motion subsets using ground-truth correspondences.}
    \label{fig:evimo_dynamic_geometry}
    \vspace{-0.25in}
\end{figure}

\begin{table}[t]
    \centering
\captionsetup{skip=3pt}
          \caption{Video depth estimation ablations on
          DSEC and EventKitchen.}
          \label{tab:ablations_dsec_eventkitchen}

          \setlength{\tabcolsep}{3pt}
          \renewcommand{\arraystretch}{0.88} 
          \setlength{\aboverulesep}{0.25ex}  
          \setlength{\belowrulesep}{0.25ex}  
          \resizebox{0.90\linewidth}{!}{%
              \begin{tabular}{lrrrr}
                  \toprule
                  & \multicolumn{2}{c}{DSEC}
                  & \multicolumn{2}{c}{EventKitchen} \\
                  \cmidrule(lr){2-3}\cmidrule(lr){4-5}
                  Condition
                  & AbsRel $\downarrow$ & $\delta_1$ $\uparrow$
                  & AbsRel $\downarrow$ & $\delta_1$ $\uparrow$ \\
                  \midrule
                  \multicolumn{5}{c}{\textit{Input modalities}} \\
                  RGB only
                  & 0.078 & 0.940 & 0.135 & 0.807 \\
                  Ev. only
                  & 0.394 & 0.381 & 0.247 & 0.615 \\
                  Ev. + E2VID
                  & 0.500 & 0.330 & 0.184 & 0.722 \\
                  Ours (Ev. + RGB)
                  & \textbf{0.047} & \textbf{0.977}
                  & \textbf{0.117} & \textbf{0.867} \\
                  \midrule
                  \multicolumn{5}{c}{\textit{Input noise}} \\
                  RGB noise
                  & 0.101 & 0.901 & 0.133 & 0.836 \\
                  Ev. noise
                  & 0.051 & 0.973 & 0.120 & 0.863 \\
                  w/o noise
                  & \textbf{0.047} & \textbf{0.977} & \textbf{0.117} & \textbf{0.867} \\
                  \midrule
                  \multicolumn{5}{c}{\textit{Model \& loss variants}} \\
                  w/o RVT
                  & 0.095 & 0.913 & 0.162 & 0.760 \\
                  w/o $\mathcal{L}_{rel}$ w/o $\mathcal{L}_{dir}$ & 0.096 & 0.906 & 0.139 & 0.794 \\
                  w/o $\mathcal{L}_{rel}$ & 0.101 & 0.893 & 0.136 & 0.803 \\
                  w/o $\mathcal{L}_{dir}$ & 0.098 & 0.908 & 0.137 & 0.799 \\
                  PAGE-4D (FT.)
                  & 0.075 & 0.945 & 0.130 & 0.811 \\
                  Ours (w. RVT)
                  & \textbf{0.047} & \textbf{0.977}
                  & \textbf{0.117} & \textbf{0.867} \\
            \midrule
            \multicolumn{5}{c}
            {\textit{Staleness conditioning @ F/4}} \\
                  w/o stale.
                  & 0.092 & 0.920 & 0.162 & 0.785 \\
                  wrong stale.
                  & 0.097 & 0.917
                  & 0.162 & 0.780 \\
                  Ours
                  & \textbf{0.077} & \textbf{0.945}
                  & \textbf{0.154} & \textbf{0.795} \\
                  \bottomrule
              \end{tabular}%
          }
          \vspace{-0.2in}
\end{table}

\noindent\textbf{4D Reconstruction under Temporal Aliasing.} The finite frame rate of RGB cameras can lead to temporal aliasing when scene motion is undersampled. \namess addresses this limitation by formulating reconstruction over $N$ time steps, at each of which the model receives an event voxel and the most recently captured RGB frame, with RGB staleness explicitly encoded in the fusion modules. We evaluate this setting on EVIMO by progressively reducing the RGB frame rate while keeping the event update and reconstruction rates fixed (Figure~\ref{fig:evimo_rgb_fps}). At RGB rate $F/k$, each image is held for $k$ reconstruction steps with staleness $0$ to $k-1$, giving maxima of $1$ and $3$ at $F/2$ and $F/4$, respectively. Across all evaluated frame rates, \namess achieves lower AbsRel and higher threshold accuracy than PAGE-4D in both motion subsets. At $F/8$, fast-motion threshold accuracy increases from 0.447 for full-context PAGE-4D interpolation to 0.551 for \name, a 23.27\% relative improvement (Figure~\ref{fig:evimo_rgb_fps}(b)).

\noindent\textbf{4D Reconstruction under Low-Light Conditions.} Low-light conditions present another challenge for RGB-based 4D reconstruction. EAG3R~\cite{wu2026eag3r} uses a multi-stage event--RGB reconstruction pipeline. Since its implementation is not publicly available, we compare Neuro4D against EAG3R using the results reported in its original publication on MVSEC's three nighttime sequences, following the same evaluation protocol (Table~\ref{tab:mvsec_night_depth}). Within a single feed-forward architecture, \namess achieves the best results in all six sequence--metric comparisons.
\\
\noindent\textbf{Ablation Studies.} Table~\ref{tab:ablations_dsec_eventkitchen} presents ablations under four conditions. (a) \textit{Input modalities:} We evaluate RGB-only and events-only inputs, as well as replacing RGB frames with images reconstructed from events using E2VID \cite{e2vid1,e2vid2}. Fusing RGB and events with \namess achieves the lowest video depth estimation error. (b) \textit{Input noise:} We add Gaussian noise to RGB images ($\sigma=0.2$) or event voxels ($\sigma=0.5$). Both perturbations increase reconstruction error, with a larger degradation under the tested RGB-noise setting. (c) \textit{Model and loss variants:} To control for additional training, we fine-tune RGB-only PAGE-4D using the same datasets, loss, and training schedule as \name, with comparable trainable parameter counts (25.2M for PAGE-4D versus 26.3M for \name). Replacing the RVT event encoder with a three-layer CNN increases DSEC AbsRel from 0.047 to 0.095, a relative increase of 102.13\%. Removing either or both of the additional loss terms, $\mathcal{L}_{\mathrm{rel}}$ and $\mathcal{L}_{\mathrm{dir}}$, also increases reconstruction error, supporting their contribution to reconstruction accuracy. (d) \textit{Staleness conditioning:} We evaluate all variants at an RGB frame rate of $F/4$, where $F$ denotes the original frame rate. In \textit{w/o stale.}, staleness is always set to zero despite repeated RGB inputs. In \textit{wrong stale.}, repeated RGB frames are assigned randomly corrupted staleness values. Both variants increase video depth estimation error, with incorrect staleness producing the lowest threshold accuracy on both datasets. These results support accurate encoding of RGB staleness.

\noindent\textbf{Computational Cost.}
For an eight-frame input sequence, \namess requires 22.90 TFLOPs versus 22.34 for PAGE-4D (2.862 versus 2.792 TFLOPs per frame), a 2.51\% increase from event encoding and fusion.

\noindent\textbf{Moving-Object Geometry and Temporal Accuracy.}
Figure~\ref{fig:evimo_dynamic_geometry} evaluates depth-derived moving-object geometry and camera-frame temporal accuracy using ground-truth correspondences. \namess achieves lower relative 3D error and normalized EPE than all evaluated RGB baselines across both motion subsets and all RGB capture rates.
At $F/8$, compared with full-context PAGE-4D interpolation, \namess reduces relative 3D error from 0.387 to 0.260 on fast-motion sequences and from 0.225 to 0.142 on slow-motion sequences.
The corresponding normalized EPE decreases from 1.808 to 0.946 and from 2.452 to 1.350, respectively.
These results demonstrate improved moving-object geometry and more accurate camera-frame coordinate changes under sparse RGB capture.
\section{Conclusion}
\label{sec:conclusion}

In this work, we present \name, an event--RGB fusion approach for reconstructing dynamic 3D scenes over time, a task known as 4D reconstruction. It is the first single-stage feed-forward event--RGB 4D reconstruction model to jointly predict depth, camera poses, and dynamic pointmaps. Its fusion mechanism addresses three limitations of traditional RGB-based 4D reconstruction: fast object motion, temporal aliasing, and low-light conditions. \namess improves threshold accuracy over the state of the art by 10.11\%, 23.27\%, and 1.53--4.66\% under fast motion, temporal aliasing at $F/8$, and low light, respectively.

\section{Acknowledgments}

This research was supported by the Singapore National Research Foundation (NRF), Prime Minister’s Office, Singapore, under its Campus for Research Excellence and Technological Enterprise (CREATE) programme. The Mens, Manus, and Machina (M3S) is an interdisciplinary research group (IRG) of the Singapore-MIT Alliance for Research and Technology (SMART) centre.

{
    \small
    \bibliographystyle{ieeenat_fullname}
    \bibliography{main}
}



\end{document}